\documentclass[journal]{IEEEtran}

\ifCLASSINFOpdf
\usepackage[pdftex]{graphicx}
\else
\usepackage[dvips]{graphicx}
\fi

\usepackage{caption}
\usepackage{amsmath,amssymb,amsfonts}
\usepackage{bm}
\usepackage[numbers,sort]{natbib}
\usepackage{booktabs}
\usepackage{multirow}
\usepackage{subfig}
\usepackage{xcolor}
\usepackage{url}
\usepackage{enumitem}
\usepackage[colorlinks=true, linkcolor=blue, citecolor=blue, urlcolor=blue]{hyperref}
\usepackage{algorithm}    
\usepackage{algpseudocode}

\begin{document}

\title{CPTFNet: Category-Prototype Guided Attention and Task-Feedback Correction Network for HSI-LiDAR Classification}
\author{Qiya Song, Huiyun Liu, Shutao Li,~\IEEEmembership{Fellow,~IEEE}, Renwei Dian,~\IEEEmembership{Member,~IEEE}, Yuanfa Ji and Xiangbin Liu
		\thanks{
This work is supported in part by the National Natural Science Foundation of China under Grant 62401204, 62406305, the Science and Technology Innovation Program of Hunan Province under Grant 2026RC3152 \textit{(Corresponding author: Renwei Dian.)}
        }
}
\maketitle
\begin{abstract}
Although hyperspectral image (HSI) and Light Detection and Ranging (LiDAR) data capture complementary spectral and structural information, jointly classifying these two modalities remains challenging. Existing HSI-LiDAR fusion methods, however, primarily rely on feature- or token-level interactions, with limited use of category-associated semantic prototypes to guide cross-modal attention. Moreover, classification predictions are seldom fed back to correct misclassified fused representations using task-level prototypes. To address these limitations, we propose the Category-Prototype Guided Attention and Task-Feedback Correction Network (CPTFNet). The Category-Prototype Guided Attention (CPGA) module constructs modality-aware category-associated semantic prototypes, stabilizes them with a momentum-based memory, and uses them as semantic anchors to enhance HSI features through cross-modal attention. The Task-Feedback Correction (TFC) module integrates HSI and CPGA features through joint-gated fusion. It uses preliminary predictions to identify misclassified training samples. Their fused features are then adaptively corrected toward target-class prototypes based on prototype distortion and prediction confidence. Correctly classified samples update the task-level prototypes during training, and the explicit correction branch is disabled during inference. Experiments on three public HSI-LiDAR datasets demonstrate the effectiveness of CPTFNet.
\end{abstract}
\section{Introduction}
\label{sec:introduction}

Hyperspectral image (HSI) and LiDAR data describe the same scene through complementary physical mechanisms: the former records dense spectral signatures, whereas the latter provides elevation and structural information. Their complementary characteristics make joint classification attractive for land cover mapping~\cite{rehman2025deep}. However, the two modalities have heterogeneous feature representations, and the scarcity of labeled pixels makes it challenging to learn reliable fused features. Existing fusion networks mainly focus on interactions among modality-specific features, tokens, or predictions, with limited use of category-associated semantic references to guide these interactions. Moreover, prediction errors in many existing fusion frameworks are not explicitly used to refine misclassified fused representations. These limitations point to two complementary needs: category-associated semantic guidance for cross-modal interaction and task-level prediction feedback for feature refinement.

Existing HSI-LiDAR fusion methods have primarily differed in where and how information is exchanged between modality-specific branches. Early convolutional neural network (CNN)-based methods extract features per modality and combine them at the feature or decision level~\cite{hang2020classification}. Another line of research incorporates cross-modal exchange into attention mechanisms, often building on multi-head attention~\cite{vaswani2017ain}. Representative designs refine the classification token of each branch using the patch tokens of the other~\cite{zhao2023joint}, allow LiDAR tokens to query HSI tokens~\cite{roy2024cross}, or cross-enhance pyramid features along spatial and spectral dimensions~\cite{wang2024ms2canet}. Other studies extend cross-modal exchange across three stages~\cite{hussain2025cross} or fuse attention maps under a Kullback–Leibler (KL) constraint~\cite{tang2024multiple}. Beyond attention-based interaction, other methods explore alternative fusion architectures and learning objectives, including attention-free blocks~\cite{sun2024multiscale}, multistage complementary fusion~\cite{wang2024multistage}, common-and-unique feature decomposition~\cite{jiao2025dynamic}, and height-guided fusion with edge prediction~\cite{song2024joint}. Additional efforts explore superpixel graph modeling~\cite{wang2025s3f2net}, positive-only contrastive learning~\cite{liu2026positive}, fuzzy uncertainty modeling~\cite{zhong2026adaptive}, global-cue proxies~\cite{hu2025global}, and quaternion representations~\cite{wei2025mmqrn}.

Category prototypes provide class-level references in feature space and have been explored in several recognition and representation learning tasks. They have been learned at multiple granularities for segmentation~\cite{yu2025rethinking}, rectified for cross-domain HSI classification~\cite{qin2024few}, and used as anchors for hard-negative mining~\cite{yuan2025weighted}. Closely related studies have incorporated prototypes into attention mechanisms, using them either as queries for cross-modal retrieval~\cite{gao2025prototype} or as keys and values for feature reconstruction~\cite{tang2025rethinking}. However, the use of category-associated prototypes that integrate information from both modalities to guide cross-modal attention remains relatively unexplored.

Previous studies have explored different strategies to handle difficult or unreliable samples, including selecting or weighting samples according to their estimated difficulty~\cite{xu2025hbrw}, filtering pseudo-labels by a confidence threshold~\cite{ghamsarian2025feedback} or an uncertainty estimate~\cite{yang2026perceive}, and refining pixels identified as unreliable by the observation model~\cite{liu2025selective}. Feature refinement has also been explored through class-center constraints. The center loss pulls samples toward their corresponding class centers~\cite{wen2016dfl}, and the conditional boundary loss in~\cite{wu2023conditional} uses local class centers to refine boundary features. Other methods enhance feature representations through progressive spatial-spectral constraints~\cite{fu2025progressive} or by combining spectral correction with contrastive learning~\cite{zhang2025spatial}. Despite these efforts, leveraging task-level prediction feedback to identify misclassified fused samples and refine their representations toward target-class prototypes remains relatively underexplored.

CPTFNet is designed around these two needs. The Category-Prototype Guided Attention (CPGA) module constructs modality-aware category-associated prototypes from the HSI and LiDAR feature maps and stabilizes them with a momentum memory. These prototypes serve as the keys and values in a cross-modal attention mechanism, with HSI features as queries, thereby enabling the retrieval of complementary semantic information from both modalities. The Task-Feedback Correction (TFC) module fuses the HSI and CPGA features through a joint gate. It then uses task-level prediction feedback to identify misclassified training samples and guide their fused representations toward the corresponding ground-truth class prototypes. Because this correction requires ground-truth labels, it is activated only during training; the gated fusion, however, remains active during inference.

The main contributions are as follows:

\begin{enumerate}[wide=0pt, labelindent=1em, labelsep=0.5em, align=left]
    \item To incorporate category-associated semantic guidance into cross-modal attention, the CPGA module is proposed. It constructs category-associated semantic prototypes, stabilizes them through a momentum-based memory, and uses them as anchors for complementary cross-modal feature enhancement.
    \item To exploit task-level prediction feedback for fused feature refinement, the TFC module is proposed. It identifies misclassified training samples and adaptively refines their fused features toward target-class prototypes based on prototype distortion and prediction confidence.
    \item Extensive experiments on three public HSI-LiDAR datasets demonstrate the effectiveness of CPTFNet, which achieves the best classification accuracy across all three datasets.
\end{enumerate}

The remainder of this paper is organized as follows: Section II reviews related work. Section III presents the proposed framework. Section IV reports experimental results. Section V concludes the paper.

\section{Related Work}
\label{sec:related}

\subsection{Category Prototypes: Construction and Usage}

Prototypical networks classify a query by its distance to the class means~\cite{snell2017pfn}. Since prototype quality depends on the support samples, subsequent studies have explored different strategies to obtain more representative prototypes. Some methods refine outlying support features and generate additional samples with a generative adversarial network (GAN)~\cite{luo2025gprn}. Other strategies expand the support set through query-driven label propagation~\cite{wu2025prototype} or incorporate class-level part and attribute priors into prototype construction~\cite{zhang2023prototype}. Multimodal approaches incorporate textual category descriptions into visual representations~\cite{wang2025few}, and hierarchical constraints have also been explored for multi-granularity prototype learning in semantic segmentation~\cite{yu2025rethinking}. These studies provide useful insights into prototype construction and organization.

Prototypes have been used in several roles: as classifiers~\cite{zhou2022prototype}, as targets or anchors in loss functions~\cite{wen2016dfl,yuan2025weighted}, as queries~\cite{gao2025prototype}, and as keys and values in query-based attention~\cite{tang2025rethinking}. Prototypes have also been incorporated into auxiliary model components. Examples include a training-only memory with class-level prototypes aligned through a prototypical adaptation loss~\cite{liao2025memorysam}. Another example is a reliability gate that uses class-level text prototypes to correct noisy descriptions and to weight visual and textual branches in crop disease recognition~\cite{xiong2027prototype}.

Among these studies, the methods in~\cite{gao2025prototype,tang2025rethinking} are particularly relevant to CPGA, as both incorporate prototypes into attention mechanisms. In~\cite{gao2025prototype}, learnable prototypes are maintained for each modality and serve as queries in cross-modal attention to retrieve features. In~\cite{tang2025rethinking}, prototypes are estimated from a single feature stream and serve as keys and values for pixel-level queries. CPGA builds on the prototype-based key-value attention formulation in~\cite{tang2025rethinking} and extends prototype estimation to both modalities through shared mask and feature learners. For each category, it obtains modality-specific prototype estimates and combines them using learnable modality-preference weights. The aggregation is further weighted by an L2-norm-based response score, which assigns higher weights to spatial positions with stronger responses.

\subsection{Hard Samples: Selection, Reweighting, and Representation Refinement}

Some methods decide which samples to use, or how much each should contribute,
according to their learning difficulty or prediction reliability. Difficulty-based reweighting assigns each sample a weight based solely on its learning difficulty, giving harder samples greater influence during model updates~\cite{xu2025hbrw}. Pseudo-label filtering initializes a class-specific threshold from the class-wise true-positive confidence and updates it based on the model's response to the filtered data~\cite{ghamsarian2025feedback}. Uncertainty-based methods use evidential deep learning to divide pseudo-labeled data into reliable, ambiguous, and noisy subsets~\cite{yang2026perceive}. The reliable and ambiguous subsets are trained with an evidential loss and a generalized cross-entropy loss, respectively, and the noisy subset is discarded.

Beyond sample selection and reweighting, other methods directly modify or constrain the representations of selected samples. In HSI fusion, spatially or spectrally distorted pixels are identified using an observation model and reconstructed by a spectral Transformer~\cite{liu2025selective}. In semantic segmentation, the conditional boundary loss pulls each boundary pixel toward a local class center built from its correctly classified neighbors~\cite{wu2023conditional}. For HSI classification with noisy labels, selective-relaxed contrastive learning groups low-confidence samples into a super-class instead of discarding them~\cite{wang2025selective}.

Other studies improve feature discriminability without explicitly applying sample-wise feature correction. In cross-domain segmentation, prototypical contrastive knowledge is distilled from a vision foundation model, pseudo-labels are refined over SAM regions, and global and class-level distributions are aligned~\cite{liu2025learning}. Feature discriminability is also improved through progressive spatial-spectral constraints~\cite{fu2025progressive} and a heterogeneity-aware network that couples spectral correction with contrastive learning~\cite{zhang2025spatial}.

Among these methods, the conditional boundary loss is most closely related to the correction mechanism in TFC, as both pull sample representations toward references derived from correctly classified samples. They differ in how the reference is built, what triggers the pull, and how the pull is applied. In the conditional boundary loss, the reference is local and recomputed at each forward pass as the average feature of the correctly classified neighbors of a boundary pixel. The pull is imposed through a loss term. In TFC, the reference is a class prototype maintained across training iterations in the fused feature space. Correction is triggered by a misclassification and implemented as an explicit correction vector. The magnitude of this vector is adaptively determined by the relative distances between the sample and the target-class and predicted-class prototypes, together with prediction confidence.

\section{Method}
\begin{figure*}[!t]
    \centering
    \includegraphics[width=1.0\textwidth]{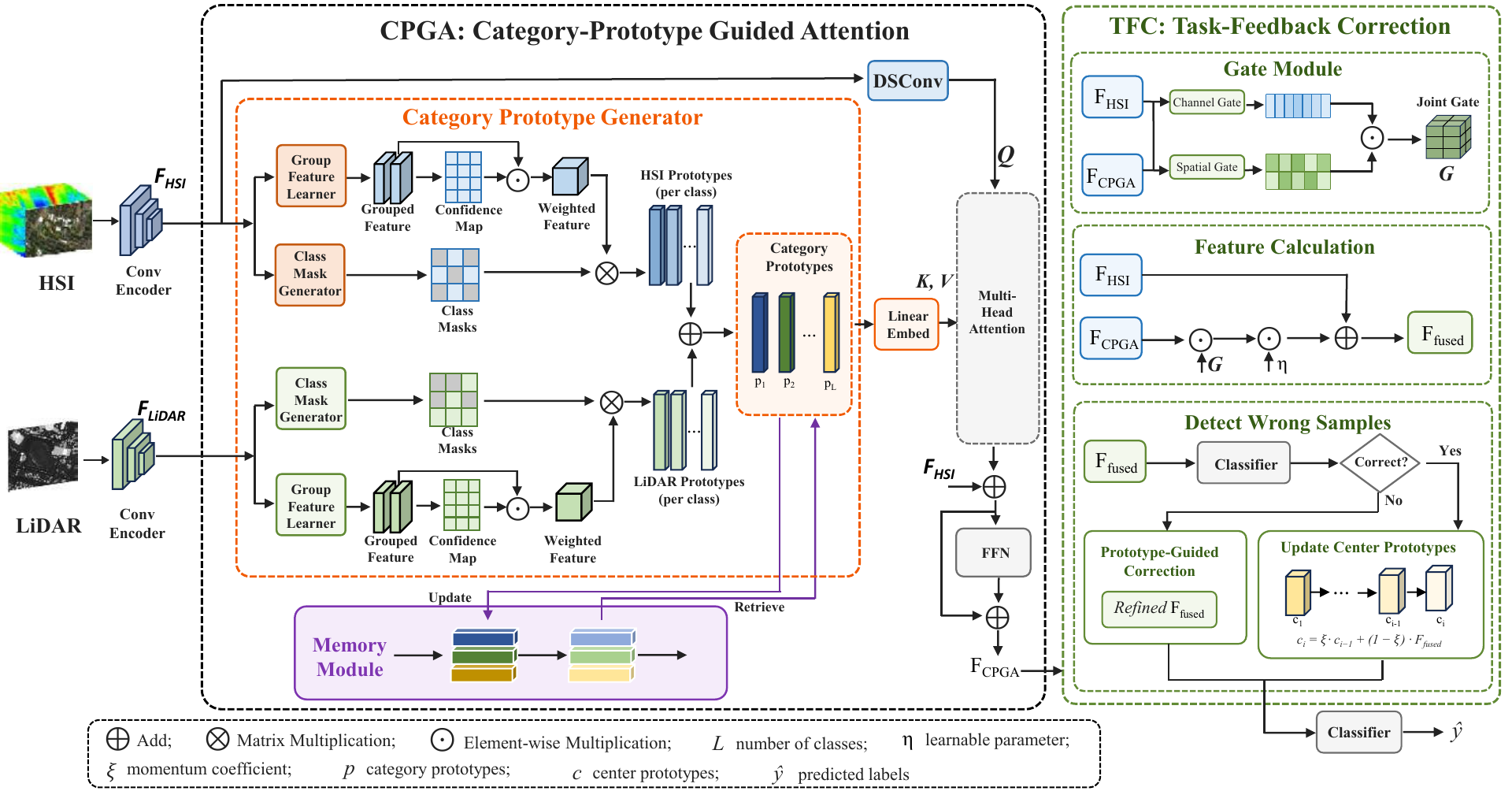}
    \captionsetup{justification=raggedright}
    \caption{Overview of the proposed CPTFNet architecture. The framework combines category-level semantic guidance with task-driven error refinement through a three-stage design. First, a dual-branch encoder extracts HSI and LiDAR features. Then, the Category-Prototype Guided Attention (CPGA) module constructs category-associated semantic prototypes and uses them as semantic anchors for cross-modal attention, providing complementary category-level information for feature enhancement. Finally, the Task-Feedback Correction (TFC) module fuses the HSI and CPGA features via a joint-gated fusion mechanism, identifies misclassified samples via task feedback, and refines them toward target-class prototypes.}
    \label{fig:framework}
\end{figure*}

\subsection{Overall Framework}
As shown in Fig.~\ref{fig:framework}, CPTFNet consists of a dual-branch feature encoder and two complementary modules: the Category-Prototype Guided Attention (CPGA) module and the Task-Feedback Correction (TFC) module. These components form a progressive framework for category-associated semantic enhancement and task-driven feature refinement.

The dual-branch encoder independently extracts deep feature maps from HSI and LiDAR inputs, yielding $F_\mathrm{HSI}$ and $F_\mathrm{LiDAR}$. The CPGA module constructs modality-aware category-associated semantic prototypes
from both feature maps. These prototypes are smoothed by a momentum-based memory
to improve their stability, and are then used as keys and values, with HSI
features serving as queries. The resulting prototype-guided cross-attention produces a category-enhanced feature map $F_\mathrm{CPGA}$.

The TFC module subsequently integrates $F_\mathrm{HSI}$ and $F_\mathrm{CPGA}$ through a joint-gated fusion mechanism. During training, preliminary predictions from the fused features are used to identify correctly classified and misclassified samples. Correctly classified samples contribute to updating the task-level prototypes, whereas misclassified samples are refined toward their corresponding target-class prototypes. The refined features are subsequently used for classification. During inference, the explicit correction branch is disabled, while joint-gated fusion remains active and the fused features are directly used for prediction.

\subsection{Dual-Branch Feature Encoding}
For HSI data, normalization and principal component analysis (PCA) are applied to reduce the spectral dimension to $30$ components. The HSI and LiDAR inputs are then processed by two independent convolutional encoders with identical architectures but modality-specific input channels. Each encoder consists of three convolutional blocks, with the number of feature channels progressively increasing to $64$, $128$, and $256$, respectively. Each block comprises a convolutional layer followed by batch normalization and LeakyReLU activation. Max pooling with a $2\times2$ kernel is applied after the first two blocks to progressively reduce the spatial resolution, while adaptive max pooling in the third block produces a fixed $2\times2$ feature map. Dropout with a rate of 
0.6 is applied after the second and third blocks to alleviate overfitting, particularly under limited-training-sample settings.

The resulting feature maps are further transformed by a $1\times1$ convolution to obtain feature representations with a common embedding dimension of $D=256$, where $D=\mathrm{FM}\times4$ and $\mathrm{FM}=64$ denotes the base channel width. The HSI features are additionally normalized by LayerNorm before entering CPGA, whereas the LiDAR features are used directly. This common dimensionality facilitates subsequent cross-modal interaction in CPGA, while the independent encoders preserve modality-specific information for subsequent semantic enhancement and fusion.

\subsection{Category-Prototype Guided Attention}
Existing fusion methods primarily perform token-level cross-modal interaction, while providing limited category-associated guidance during feature fusion. Consequently, category-associated semantic information may not be fully exploited in the fused representations. CPGA addresses this limitation by learning a set of category-associated semantic prototypes and using them to guide cross-modal attention.

The module takes HSI features $F_\mathrm{\text{HSI}}$ and LiDAR features $F_\mathrm{\text{LiDAR}}$ as input, and produces a category-enhanced feature map $F_\mathrm{\text{CPGA}}$.
The core computation can be summarized as
\[F_\mathrm{\text{CPGA}} = \mathcal{A}\bigl(F_\mathrm{\text{HSI}},\; \mathcal{G}(F_\mathrm{\text{HSI}}, F_\mathrm{\text{LiDAR}})\bigr),\]
where \(\mathcal{G}\) denotes the prototype generator that constructs a set of category-associated semantic prototypes from both modalities, and \(\mathcal{A}\) is the prototype-guided cross-attention operator that uses these prototypes as keys and values to enhance HSI features. The following subsections describe $\mathcal{G}$ and $\mathcal{A}$.

{(1) Prototype Generator $\mathcal{G}$:}
Prototype generation consists of five steps: spatial assignment, feature projection, quality estimation, prototype aggregation, and modality fusion.
Both modalities share the same mask learner $\phi_m$ and
feature learner $\phi_f$, encouraging consistent feature
transformations across modalities.
Let the input feature maps $F_{\text{HSI}}$ and $F_{\text{LiDAR}}$ have spatial size $H\times W$ and channel dimension $D$. Denote $N = H \times W$ as the number of spatial positions.

{(a) Spatial assignment.}
The mask learner $\phi_m$ is a group convolution followed by a $1\times1$ convolution. It is implemented with 4 groups to reduce parameter overhead.
It maps each spatial position to an $L$-dimensional score, where $L$ is the number of classes. In CPGA, the number of prototype slots is set equal to $L$, allowing the model to learn category-associated semantic representations under the downstream classification supervision. Softmax is applied along the spatial dimension, so that the weights in each assignment map sum to 1 over all spatial positions. This yields $L$ prototype assignment maps, each of which aggregates spatial features into a distinct semantic representation.
\begin{align}
M_{\text{HSI}} &= \operatorname{softmax}\bigl(\phi_m(F_{\text{HSI}})\bigr), \label{eq:mask_hsi} \\
M_{\text{LiDAR}} &= \operatorname{softmax}\bigl(\phi_m(F_{\text{LiDAR}})\bigr), \label{eq:mask_lidar}
\end{align}
where $M_{\text{HSI}}, M_{\text{LiDAR}} \in \mathbb{R}^{L \times N}$.

{(b) Feature projection.}
The feature learner $\phi_f$ is a group convolution that extracts a $D$-dimensional feature at each spatial location:
\begin{align}
Z_{\text{HSI}} &= \phi_f(F_{\text{HSI}}), \label{eq:feat_hsi} \\
Z_{\text{LiDAR}} &= \phi_f(F_{\text{LiDAR}}), \label{eq:feat_lidar}
\end{align}
where $Z_{\text{HSI}}, Z_{\text{LiDAR}} \in \mathbb{R}^{D \times N}$.

{(c) Feature quality estimation.}
The L2 norm is used as a lightweight proxy for the relative response strength of each spatial position. For the $k$-th spatial position ($k = 1, \dots, N$):
\begin{align}
C_{\text{HSI}}(k) &= \frac{\|z_k^{\text{HSI}}\|_2}{\max_j \|z_j^{\text{HSI}}\|_2}, \label{eq:quality_hsi} \\
C_{\text{LiDAR}}(k) &= \frac{\|z_k^{\text{LiDAR}}\|_2}{\max_j \|z_j^{\text{LiDAR}}\|_2}, \label{eq:quality_lidar}
\end{align}
where $z_k \in \mathbb{R}^{D}$ is the feature vector at the $k$-th spatial position of $Z \in \mathbb{R}^{D \times N}$, and $j$ indexes all $N$ spatial positions. The quality-weighted features are then obtained by broadcasting the scores along the channel dimension:
\begin{equation}
\tilde{Z}_{\text{HSI}} = C_{\text{HSI}} \odot Z_{\text{HSI}}, \qquad
\tilde{Z}_{\text{LiDAR}} = C_{\text{LiDAR}} \odot Z_{\text{LiDAR}},
\label{eq:quality_weighted}
\end{equation}
where $\odot$ denotes element-wise multiplication.

{(d) Prototype aggregation.}
For each modality, the $l$-th prototype is obtained by aggregating quality-weighted spatial features according to the corresponding assignment map:
\begin{align}
P_{\text{HSI}} &= M_{\text{HSI}}\, \tilde{Z}_{\text{HSI}}^\top, \label{eq:proto_hsi} \\
P_{\text{LiDAR}} &= M_{\text{LiDAR}}\, \tilde{Z}_{\text{LiDAR}}^\top, \label{eq:proto_lidar}
\end{align}
where $P_{\text{HSI}}, P_{\text{LiDAR}} \in \mathbb{R}^{L \times D}$.

The resulting $L$ modality-specific prototypes capture category-associated information from their respective modalities and provide semantic representations for subsequent cross-modal interaction. The prototype-generation process is jointly optimized with the downstream classification objective, enabling the resulting prototypes to progressively encode discriminative category-associated information.

{(e) Prototype-specific modality fusion.}
Different prototype slots may capture spectral and structural information to different extents.
A learnable matrix $W_{\text{mod}} \in \mathbb{R}^{L \times 2}$, initialized to $0.5$, captures prototype-specific modality preferences:
\begin{equation}
\alpha_l,\, \beta_l = \operatorname{softmax}(W_{\text{mod},l}), 
\end{equation}
where $W_{\text{mod},l}$ denotes the $l$-th row of
$W_{\text{mod}}$, and $\alpha_l$ and $\beta_l$ are the
corresponding HSI and LiDAR fusion weights.

The fused prototype for slot $l$ is then obtained as
\begin{equation}
p_l = \alpha_l \cdot P_{\text{HSI},l} + \beta_l \cdot P_{\text{LiDAR},l}, \label{eq:proto_fused}
\end{equation}
where $P_{\text{HSI},l}$ and $P_{\text{LiDAR},l}$ denote the
$l$-th rows of $P_{\text{HSI}}$ and $P_{\text{LiDAR}}$,
respectively. The resulting fused prototypes form the matrix
$P \in \mathbb{R}^{L \times D}$.

{(2) Prototype Memory Update:}
To reduce the variability of sample-wise prototypes under the small-sample setting, we maintain a memory bank \(M_{\mathrm{mem}}\in\mathbb{R}^{L\times D}\) to store historical prototype information. The memory bank is initialized as \(M_{\mathrm{mem}}\sim\mathcal{N}(0,\frac{1}{LD})\) with L2-normalized rows.

During training, the memory is updated using the batch-average prototypes. Let \(B\) denote the batch size, and let \(P^{(i,k)} \in \mathbb{R}^{L \times D}\) represent the fused prototype matrix of the \(i\)-th sample at training step \(k\), for \(i=1,\ldots,B\). At training step \(k\), the batch-average prototype matrix is computed as
\begin{equation}
P_{\mathrm{avg}}^{(k)} =
\frac{1}{B}\sum_{i=1}^{B}P^{(i,k)},
\label{eq:proto_avg}
\end{equation}
which is used to update the memory:
\begin{equation}
M_{\mathrm{mem}}^{(k+1)} =
(1-\mu)M_{\mathrm{mem}}^{(k)}
+\mu\,\operatorname{normalize}\bigl(P_{\mathrm{avg}}^{(k)}\bigr),
\label{eq:mem_update}
\end{equation}
where \(\mu=0.1\) is the momentum coefficient, and \(\operatorname{normalize}(\cdot)\) denotes L2 normalization along the feature dimension.

For each sample, the fused prototypes used in cross-attention are smoothed using the memory state:
\begin{equation}
\tilde{P}^{(i,k)} =
(1-\mu)P^{(i,k)}
+\mu M_{\mathrm{mem}}^{(k)}.
\label{eq:proto_smooth_unified}
\end{equation}
This operation reduces sample-wise prototype variability by combining the current prototypes with historical information accumulated from previous batches. The smoothing is applied during both training and inference. During training, the memory is updated according to Eq.~(\ref{eq:mem_update}); during inference it is kept fixed, so that each test sample is smoothed with the same frozen memory, independently of batch size and composition.

{(3) Prototype-Guided Cross-Attention $\mathcal{A}$:}
Using the smoothed prototypes $\tilde{P}$, the prototype-guided cross-attention proceeds as follows.
First, HSI features are projected to queries $Q \in \mathbb{R}^{D \times N}$ via a depthwise separable convolution $W_Q$:
\begin{equation}
Q = W_Q(F_{\text{HSI}}), \label{eq:query}
\end{equation}
while the smoothed prototypes $\tilde{P}$ are projected through a linear layer $W_P$ that doubles the channel dimension, and the output is split into keys $K$ and values $V$:
\begin{equation}
[K, V] = W_P(\tilde{P}), \quad K, V \in \mathbb{R}^{D \times L}. \label{eq:kv}
\end{equation}
For multi-head attention, $Q$, $K$, and $V$ are reshaped into $H_{\mathrm{head}}$ heads, each with dimension $d_h=D/H_{\mathrm{head}}$\, where $H_{\mathrm{head}} = 4$. For each head, the attention weights are computed from the scaled query--prototype similarities:
\begin{equation}
A = \operatorname{softmax}\left( - \frac{Q^\top K}{\sqrt{d_h}} \right), \label{eq:attn}
\end{equation}
where the softmax is applied along the prototype dimension for each
query.

The attended features are obtained by aggregating the values, followed by an output projection:
\begin{equation}
F_A=\operatorname{Proj}(VA^\top),
\label{eq:attn_out}
\end{equation}
where $\operatorname{Proj}(\cdot)$ denotes a $1\times1$ convolutional projection applied to the aggregated multi-head features, and $F_A\in\mathbb{R}^{D\times N}$. The resulting features are then reshaped to the spatial dimensions of $F_{\mathrm{HSI}}$ and added to the HSI features through a residual connection:
\begin{equation}
F_{\mathrm{out}} =
F_{\mathrm{HSI}} + \operatorname{Reshape}(F_A).
\label{eq:residual}
\end{equation}

This design assigns higher attention weights to prototypes that are
less similar to each query. Since the residual connection preserves the
original HSI features, the attention branch can incorporate additional
prototype information.

This output is then refined by a Pre-LN feed-forward network (FFN) with a
residual connection:
\begin{equation}
F_{\mathrm{CPGA}} =
F_{\mathrm{out}} +
\operatorname{FFN}\bigl(\operatorname{LN}(F_{\mathrm{out}})\bigr).
\label{eq:ffn}
\end{equation}
The FFN consists of a $1\times1$ convolution for feature expansion,
a depthwise $3\times3$ convolution with GELU activation, and a
$1\times1$ convolution for feature projection. The resulting
$F_{\mathrm{CPGA}}$ is the category-enhanced feature map.

\subsection{Task-Feedback Correction}
Many HSI-LiDAR fusion methods use predictions mainly for classification supervision, without explicitly exploiting them to guide feature refinement. TFC introduces a training-time feedback mechanism that uses preliminary predictions to identify misclassified samples and refine their fused representations. Unlike the semantic prototypes in CPGA, which guide cross-modal interaction, TFC maintains task-level prototypes in the fused feature space. For each misclassified sample, a distortion score and prediction confidence jointly determine its correction weight, while the target-class prototype defines the correction direction.

{(1) Joint-Gated Feature Fusion.}
A lightweight joint gate is constructed from the channel and spatial statistics of both modalities:
\begin{align}
G^{\text{c}} &=
\frac{
\sigma\bigl(\mathbb{E}_{H,W}[F_{\text{HSI}}]\bigr)
+
\sigma\bigl(\mathbb{E}_{H,W}[F_{\text{CPGA}}]\bigr)
}{2}, \\
G^{\text{s}} &=
\frac{
\sigma\bigl(\mathbb{E}_{\text{ch}}[F_{\text{HSI}}]\bigr)
+
\sigma\bigl(\mathbb{E}_{\text{ch}}[F_{\text{CPGA}}]\bigr)
}{2},
\end{align}
where $\sigma(\cdot)$ denotes the sigmoid function, and $\mathbb{E}_{H,W}$ and $\mathbb{E}_{\text{ch}}$ denote spatial and channel-wise average pooling, respectively. Accordingly, $G^{\text{c}}$ and $G^{\text{s}}$ encode channel-wise and spatial modulation, respectively.

The two gates are combined through broadcast multiplication:
\begin{equation}
G = G^{\text{c}} \circ G^{\text{s}},
\end{equation}
where $\circ$ denotes element-wise multiplication with broadcasting, yielding a joint gate $G\in\mathbb{R}^{D\times H\times W}$. The fused feature is then computed as
\begin{equation}
F_{\text{fused}}
=
F_{\text{HSI}}
+
\eta\left(G\odot F_{\text{CPGA}}\right),
\label{eq:fused}
\end{equation}
where \(\eta=\sigma(\eta_0)\), and \(\eta_0\) is initialized to \(0.5\).

{(2) Error Detection and Feature Pooling.}
To identify misclassified samples, the fused feature is first detached to block gradient flow:
\begin{equation}
F_{\text{task}}=\operatorname{detach}(F_{\text{fused}}).
\end{equation}
The detached feature is used only for preliminary prediction and confidence estimation. For the $i$-th sample, the detached feature is flattened by
$\operatorname{vec}(\cdot)$ and passed through the shared classifier,
parameterized by $W_{\text{cls}}$ and $b_{\text{cls}}$, to obtain the
preliminary logits:
\begin{equation}
z_i^{\mathrm{pre}}
=
W_{\text{cls}}\operatorname{vec}\!\left(F_{\text{task}}^{(i)}\right)
+
b_{\text{cls}}.
\end{equation}
The predicted label is then obtained as
\begin{equation}
\hat{y}_i
=
\arg\max\nolimits_{l\in\{1,\ldots,L\}} z_{i,l}^{\mathrm{pre}}.
\end{equation}
The pooled feature $f_i$ is computed from the original non-detached fused feature:
\begin{equation}
f_i
=
\mathbb{E}_{H,W}\!\left[F_{\text{fused}}^{(i)}\right]
\in\mathbb{R}^{D},
\qquad
\tilde{f}_i
=
\frac{f_i}{\|f_i\|_2+\epsilon},
\end{equation}
where $\tilde{f}_i$ denotes the L2-normalized pooled feature, and $\epsilon$ is a small constant for numerical stability. The prediction confidence is computed as
\begin{equation}
q_i = \operatorname{softmax}(z_i^{\mathrm{pre}})_{\hat{y}_i},
\end{equation}
where the subscript $\hat{y}_i$ selects the probability corresponding to the predicted class. 
\begin{table*}[!t]
\centering
\caption{Classification performance comparison on the Houston2013 dataset}
\label{tab:houston_sota}
\renewcommand{\arraystretch}{1.25}
\resizebox{\textwidth}{!}{
\begin{tabular}{c l ccccccccc}
\toprule
No. & Class (Train/Test)
& Coupled-CNNs
& FusionHCT
& HFSNet
& MICF-Net
& M2FNet
& DCU-Net
& ACFFN
& mPMCL
& Ours \\
\midrule

1 & Healthy Grass (20/1231)
& 93.51$\pm$3.86
& 93.84$\pm$4.31
& 93.17$\pm$4.58
& 90.76$\pm$3.66
& 90.39$\pm$4.35
& 92.47$\pm$3.68
& 93.61$\pm$4.67
& 94.70$\pm$4.42
& \textbf{94.91$\pm$4.10} \\

2 & Stressed Grass (20/1234)
& 97.95$\pm$3.17
& 95.98$\pm$4.63
& 91.94$\pm$5.21
& 97.08$\pm$2.94
& 93.63$\pm$5.25
& 94.73$\pm$5.16
& 93.82$\pm$4.95
& 96.75$\pm$3.23
& \textbf{98.18$\pm$2.95} \\

3 & Synthetic Grass (20/677)
& 99.68$\pm$0.37
& 99.57$\pm$0.49
& 99.72$\pm$0.57
& 99.84$\pm$0.39
& 99.57$\pm$0.55
& 99.79$\pm$0.25
& 99.51$\pm$0.57
& \textbf{99.96$\pm$0.07}
& 99.75$\pm$0.43 \\

4 & Tree (20/1224)
& 98.50$\pm$2.35
& 96.76$\pm$3.45
& 96.73$\pm$2.53
& 98.58$\pm$2.06
& 95.02$\pm$3.35
& 97.88$\pm$2.56
& 95.16$\pm$3.49
& 97.37$\pm$2.95
& \textbf{99.31$\pm$1.71} \\

5 & Soil (20/1222)
& 99.49$\pm$0.52
& \textbf{99.99$\pm$0.02}
& 99.45$\pm$0.58
& 99.68$\pm$0.44
& 95.55$\pm$5.69
& 99.08$\pm$1.00
& 99.81$\pm$0.16
& 99.89$\pm$0.32
& 99.82$\pm$0.30 \\

6 & Water (20/305)
& 97.84$\pm$3.72
& \textbf{98.33$\pm$3.88}
& 93.11$\pm$4.66
& 97.64$\pm$3.70
& 96.10$\pm$4.07
& 95.18$\pm$3.49
& 96.59$\pm$4.09
& 97.34$\pm$3.39
& 97.34$\pm$4.05 \\

7 & Residential (20/1248)
& 94.54$\pm$3.40
& 88.53$\pm$2.55
& 88.45$\pm$5.19
& 95.24$\pm$2.47
& 91.97$\pm$3.47
& 94.05$\pm$2.70
& \textbf{96.41$\pm$1.63}
& 91.38$\pm$4.15
& 95.46$\pm$2.76 \\

8 & Commercial (20/1224)
& 87.11$\pm$6.47
& 81.56$\pm$6.28
& 86.67$\pm$6.66
& 83.33$\pm$5.02
& 86.63$\pm$6.50
& 84.69$\pm$6.35
& \textbf{90.86$\pm$3.97}
& 86.00$\pm$5.02
& 87.89$\pm$4.61 \\

9 & Road (20/1232)
& 86.99$\pm$4.33
& 84.32$\pm$4.92
& 80.93$\pm$5.50
& 87.94$\pm$3.88
& 86.42$\pm$4.98
& 86.44$\pm$4.11
& \textbf{90.87$\pm$3.91}
& 86.63$\pm$4.44
& 87.22$\pm$3.29 \\

10 & Highway (20/1207)
& 92.25$\pm$4.21
& 96.45$\pm$2.11
& 78.89$\pm$7.23
& 88.17$\pm$5.36
& 89.93$\pm$3.33
& 84.23$\pm$7.64
& 93.77$\pm$3.33
& \textbf{97.31$\pm$2.46}
& 96.09$\pm$2.97 \\

11 & Railway (20/1215)
& \textbf{95.98$\pm$1.94}
& 95.32$\pm$3.85
& 90.58$\pm$4.59
& 95.17$\pm$1.31
& 92.58$\pm$3.74
& 92.66$\pm$4.21
& 94.63$\pm$3.69
& 95.52$\pm$3.95
& 95.13$\pm$2.25 \\

12 & Parking Lot1 (20/1213)
& 86.97$\pm$6.52
& 84.10$\pm$6.57
& 86.80$\pm$4.19
& 83.45$\pm$3.93
& 85.16$\pm$6.38
& \textbf{88.71$\pm$4.46}
& 85.38$\pm$6.59
& 88.06$\pm$5.64
& 88.11$\pm$5.33 \\

13 & Parking Lot2 (20/449)
& \textbf{98.60$\pm$1.58}
& 97.86$\pm$1.42
& 85.39$\pm$7.43
& 97.53$\pm$1.66
& 96.10$\pm$3.21
& 98.11$\pm$1.82
& 93.23$\pm$3.36
& 97.55$\pm$2.03
& 98.11$\pm$1.52 \\

14 & Tennis Court (20/408)
& \textbf{100.00$\pm$0.00}
& 99.88$\pm$0.25
& 99.88$\pm$0.20
& \textbf{100.00$\pm$0.00}
& 98.46$\pm$2.12
& 99.09$\pm$1.40
& \textbf{100.00$\pm$0.00}
& \textbf{100.00$\pm$0.00}
& 99.78$\pm$0.39 \\

15 & Running Track (20/640)
& 99.59$\pm$0.63
& \textbf{100.00$\pm$0.00}
& 99.67$\pm$0.47
& 99.98$\pm$0.05
& 98.66$\pm$2.15
& 99.81$\pm$0.28
& 99.78$\pm$0.46
& 99.98$\pm$0.05
& \textbf{100.00$\pm$0.00}\\

\midrule

\multicolumn{2}{c}{OA (\%)}
& 94.34$\pm$0.87
& 92.95$\pm$1.07
& 90.54$\pm$1.44
& 93.18$\pm$1.25
& 91.97$\pm$1.06
& 92.74$\pm$0.97
& 94.24$\pm$0.89
& 94.34$\pm$1.16
& \textbf{95.06$\pm$0.94} \\

\multicolumn{2}{c}{AA (\%)}
& 95.27$\pm$0.71
& 94.17$\pm$0.86
& 91.43$\pm$1.22
& 94.29$\pm$0.97
& 93.08$\pm$0.86
& 93.80$\pm$0.87
& 94.90$\pm$0.73
& 95.23$\pm$1.02
& \textbf{95.81$\pm$0.80} \\

\multicolumn{2}{c}{Kappa (\%)}
& 93.88$\pm$0.94
& 92.38$\pm$1.16
& 89.77$\pm$1.56
& 92.62$\pm$1.35
& 91.32$\pm$1.14
& 92.15$\pm$1.04
& 93.77$\pm$0.96
& 93.88$\pm$1.25
& \textbf{94.66$\pm$1.02} \\

\bottomrule
\end{tabular}
}
\end{table*}

{(3) Task-Level Prototype Update.}
Task-level prototypes $C$ are updated using correctly classified samples, while misclassified samples are excluded to prevent prototype drift. The updated prototypes are then used for distortion estimation and feature correction.
For a correct sample of class $l$ with confidence $q_i$, its L2-normalized feature \(\tilde{f}_i\) updates the prototype as
\begin{equation}
{C}_l \leftarrow
\begin{cases}
\tilde{f}_i, &\!\!\!\!\!\!\!\!\!\!\!\!\!\!\!\!\!\!\!\!\!\!\!\!\!\!\!\!\!\!\!\!\!\!\!\!\!\!\!\!\!\!\!\!\!\!\!\!\!\!\!\!\!\!\!\!\!\!\!\!\!\!\!\!\!\!\!\!\!\!\!\!\ \text{if class $l$ has not been initialized yet} \\[4pt]
\text{normalize}\bigl(\xi\,{C}_l + (1-\xi)\,q_i^2\,\tilde{f}_i\bigr), & \text{otherwise}
\end{cases}
\label{eq:proto_update}
\end{equation}
where $\xi=0.95$ is the momentum coefficient, and $q_i^2$ scales the contribution of each correct sample by its prediction confidence, so that more confident samples have a larger effect on the prototype.

\begin{figure}[!t]
    \centering
    \includegraphics[width=\columnwidth]{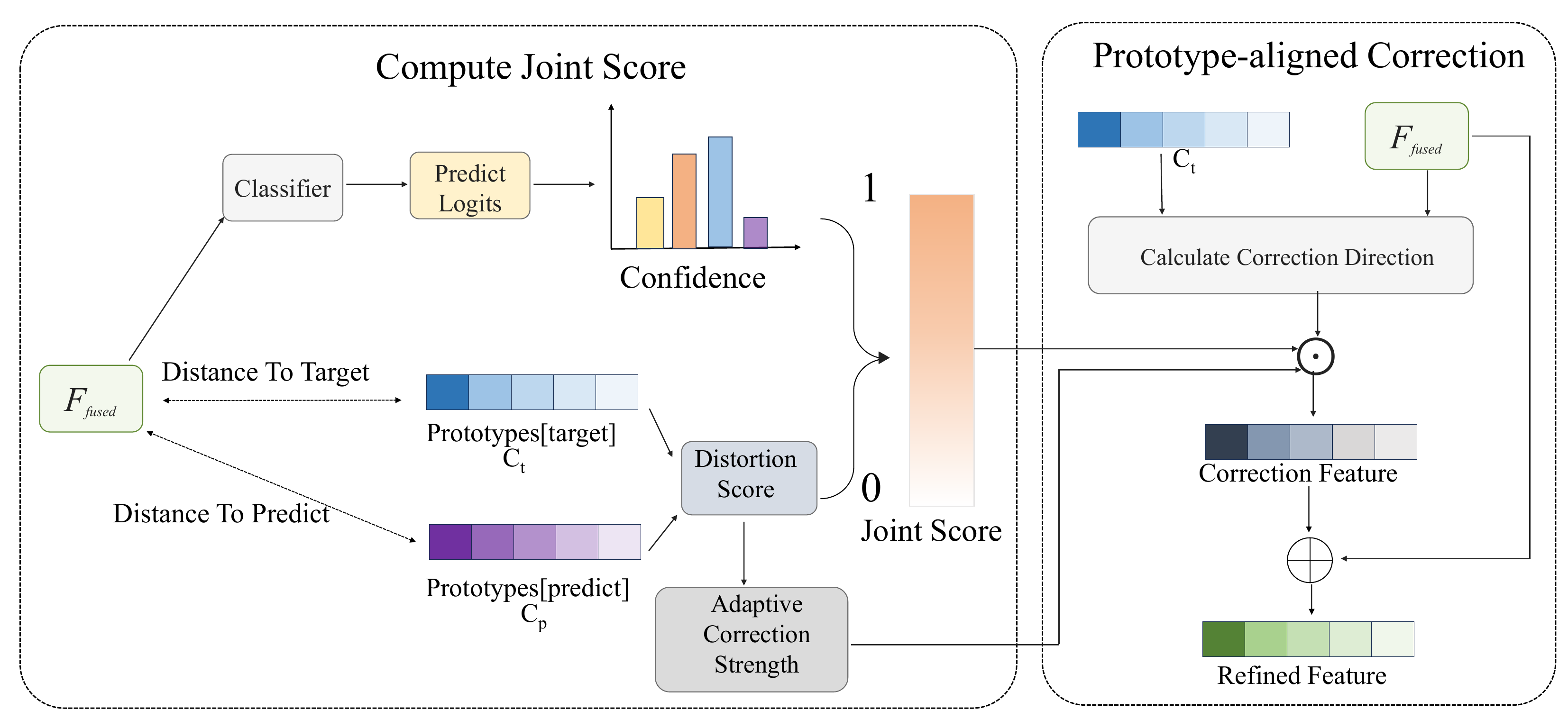}
    \captionsetup{justification=raggedright}
    \caption{Detailed structure of the Refined component in TFC. It identifies misclassified samples and guides their fused features toward the corresponding target-class prototypes. The correction magnitude is adaptively determined by the relative distances to the target-class and predicted-class prototypes, together with the prediction confidence.}
    \label{fig:TFC_detail}
\end{figure}

{(4) Prototype Distortion and Misclassified Sample Weighting.}
Fig.~\ref{fig:TFC_detail} illustrates the overall refinement pipeline for misclassified samples. To indicate whether both the target-class and predicted-class prototypes of a sample have been initialized, we define
\begin{equation}
v_i = m_{y_i}\,m_{\hat{y}_i},
\end{equation}
where $m_l=1$ if the prototype of class $l$ has been initialized and
$m_l=0$ otherwise.

For a misclassified sample with valid prototypes, let $c_{t}$ and $c_{p}$ denote the normalized
prototypes of its target and predicted classes, respectively:
\begin{equation}
c_{t} =
\frac{C_{y_i}}{\|C_{y_i}\|_2+\epsilon},
\qquad
c_{p} =
\frac{C_{\hat{y}_i}}{\|C_{\hat{y}_i}\|_2+\epsilon}.
\end{equation}
The prototype distortion score is defined as
\begin{equation}
S_i =
\begin{cases}
\max\left(
0,\;
\|\tilde{f}_i-c_{t}\|_2
-
\|\tilde{f}_i-c_{p}\|_2
\right), &
\hat{y}_i\neq y_i,\;v_i=1,\\[4pt]
0, & \text{otherwise}.
\end{cases}
\label{eq:distortion}
\end{equation}
A positive $S_i$ indicates that the sample is closer to its predicted-class prototype than to its target-class prototype.

The correction weight is determined by combining the distortion score
with the prediction confidence:
\begin{equation}
w_i^{\mathrm{raw}} = (1-q_i)\,S_i.
\label{eq:raw_weight}
\end{equation}
Here the factor $(1-q_i)$ assigns larger weights to less confident
predictions.

The weights are normalized across the current batch:
\begin{equation}
w_i =
\displaystyle
\frac{w_i^{\mathrm{raw}}}
{\max_{j\in\mathcal{B}} w_j^{\mathrm{raw}} +\epsilon},
\label{eq:weight_norm}
\end{equation}
where $\mathcal{B}$ denotes the current batch. The resulting weight
$w_i$ controls each sample's contribution to feature correction.

{(5) Prototype-Guided Feature Correction.}
For each sample to be corrected, the correction direction points from its normalized feature $\tilde{f}_i$ toward the target-class prototype $c_{t}$:
\begin{equation}
{r}_i =
\frac{{c}_{t}-\tilde{f}_i}
{\|{c}_{t}-\tilde{f}_i\|_2+\epsilon}.
\label{eq:corr_dir}
\end{equation}

The correction strength is adaptively controlled by the batch-normalized distortion score:
\begin{equation}
\overline{S}_i =
\frac{S_i}
{\max_{j\in\mathcal B}S_j+\epsilon}.
\label{eq:distortion_norm}
\end{equation}
The adaptive correction strength is then calculated as
\begin{equation}
\lambda_i =
\lambda_0\cdot\overline{S}_i\cdot\sigma(\gamma),
\label{eq:corr_strength}
\end{equation}
where $\lambda_0=0.15$ is the base correction strength and $\gamma$ is a learnable scalar initialized to $0.2$.

The final correction vector is obtained by combining the correction direction, adaptive strength, and sample weight:
\begin{equation}
\Delta f_i = \lambda_i w_i {r}_i.
\end{equation}
The correction vector $\Delta f_i \in \mathbb{R}^{D\times1\times1}$ is broadcast over the spatial dimensions and added to the fused feature map:
\begin{equation}
F_{\text{TFC}}^{(i)} = F_{\text{fused}}^{(i)} + \Delta f_i.
\label{eq:tfc_out}
\end{equation}
The resulting $F_{\text{TFC}}^{(i)}$ is clipped element-wise to $[-3,3]$ for numerical stability and then fed into the classification head.

Importantly, prototype-guided correction is performed only during training, where ground-truth labels are available. The classification loss computed from the corrected features provides additional supervision to the shared feature extraction network, encouraging more discriminative fused representations. During inference, the explicit correction branch is disabled, and TFC improves inference performance through the learned network parameters, without using any ground-truth label.

\subsection{Training Objective and Distillation-Based Stabilization}

The overall loss combines supervised classification on three branches with a teacher--student distillation regularizer. The three classification heads are attached to the HSI encoder (branch $hsi$), the LiDAR encoder (branch $lidar$), and the TFC module (branch $fusion$), respectively. Their individual losses encourage both modality-specific and fused features to be discriminative. In addition, a teacher--student distillation strategy is employed to regularize student optimization under limited labeled samples. The teacher parameters are updated using an exponential moving average (EMA) of the student parameters.

{Supervised Classification Loss:}
For each branch $b \in \{hsi, lidar, fusion\}$, let ${z}^{(i)}_b$ denote the logits of the $i$-th sample and $y_i$ its ground-truth label. The cross-entropy loss for branch $b$ is defined as:
\begin{equation}
\mathcal{L}_{\mathrm{ce}}^b =
-\frac{\sum_{i=1}^{B} \pi_{y_i}
\log \frac{\exp\!\bigl({z}^{(i)}_{b,y_i}\bigr)}
{\sum_{l=1}^L \exp\!\bigl({z}^{(i)}_{b,l}\bigr)}}
{\sum_{i=1}^{B}\pi_{y_i}},
\end{equation}
where $\pi_l$ denotes the class weight for class $l$. Following inverse-frequency weighting, $\pi_l = 1/(N_l+\epsilon)$, where $N_l$ is the number of training samples in class $l$ and $\epsilon$ is a small constant. In our balanced few-shot setting, the class weights are approximately equal.

The full supervised term is the sum of the losses over the three branches:
\begin{equation}
\mathcal{L}_{\mathrm{ce}} =
\mathcal{L}_{\mathrm{ce}}^{hsi} +
\mathcal{L}_{\mathrm{ce}}^{lidar} +
\mathcal{L}_{\mathrm{ce}}^{fusion}.
\label{eq:ce_total}
\end{equation}

{Training Stabilization via Distillation:}
The teacher network shares the same architecture as the student. Its parameters are initialized by copying those of the student, i.e., $\theta_t^{(0)} \leftarrow \theta_s^{(0)}$. During training, the teacher is kept in evaluation mode and excluded from gradient-based optimization. Its parameters are updated using EMA, which combines the previous teacher parameters with the current student parameters. After each student optimization step, the update is given by:
\begin{equation}
\theta_t^{(k+1)} =
\tau\,\theta_t^{(k)} +
(1-\tau)\,\theta_s^{(k+1)},
\label{eq:ema}
\end{equation}
where $k$ denotes the optimization step and $\tau=0.999$ is the momentum coefficient.

Distillation is applied to all three branches to regularize both modality-specific and fused predictions. At each update, the teacher generates logits $({z}_{t,hsi}^{(i)}, {z}_{t,lidar}^{(i)}, {z}_{t,fusion}^{(i)})$ for the three branches. Let $\rho(\cdot)$ denote the softmax function. A temperature $T=3$ is applied to soften the predictions, and the KL divergence from teacher to student is computed as:
\begin{equation}
\begin{aligned}
\mathcal{L}_{\mathrm{kd}} = \frac{T^2}{B}\sum_{i=1}^B \Big[ 
    & D_{\mathrm{KL}}\left(
    \rho\left(\frac{{z}_{t,hsi}^{(i)}}{T}\right)
    \parallel
    \rho\left(\frac{{z}_{s,hsi}^{(i)}}{T}\right)\right) + \\
    & D_{\mathrm{KL}}\left(
    \rho\left(\frac{{z}_{t,lidar}^{(i)}}{T}\right)
    \parallel
    \rho\left(\frac{{z}_{s,lidar}^{(i)}}{T}\right)\right) + \\
    & D_{\mathrm{KL}}\left(
    \rho\left(\frac{{z}_{t,fusion}^{(i)}}{T}\right)
    \parallel
    \rho\left(\frac{{z}_{s,fusion}^{(i)}}{T}\right)\right) \Big].
\end{aligned}
\label{eq:kd_total}
\end{equation}
The factor $T^2$ compensates for the gradient scaling introduced by temperature.

{Overall Training Loss:}
The total objective is a weighted sum of the supervised and distillation terms:
\begin{equation}
\mathcal{L} = \mathcal{L}_{\mathrm{ce}} +
\omega\,\mathcal{L}_{\mathrm{kd}},
\label{eq:total_loss}
\end{equation}
where $\omega=0.5$ balances the two terms.

\section{Experiments}
\begin{table*}[!t]
\centering
\caption{Classification performance comparison on the MUUFL dataset}
\label{tab:MUUFL_sota}
\renewcommand{\arraystretch}{1.25}
\resizebox{\textwidth}{!}{
\begin{tabular}{c l ccccccccc}
\toprule
No. & Class (Train/Test)
& Coupled-CNNs
& FusionHCT
& HFSNet
& MICF-Net
& M2FNet
& DCU-Net
& ACFFN
& mPMCL
& Ours \\
\midrule

1 & Trees (20/23226)
& 88.62$\pm$3.14
& 84.94$\pm$2.34
& 86.16$\pm$2.56
& 88.29$\pm$1.74
& 84.48$\pm$3.70
& 88.70$\pm$1.85 
& \textbf{88.74$\pm$1.42}
& 87.25$\pm$3.37
& 88.70$\pm$2.19\\

2 & Mostly grass (20/4250)
& 75.82$\pm$4.56
& 74.29$\pm$6.46
& \textbf{79.00$\pm$4.46}
& 74.06$\pm$8.60
& 67.25$\pm$9.94
& 75.64$\pm$4.54
& 71.04$\pm$5.68
& 76.72$\pm$3.52
& 78.08$\pm$4.26 \\

3 & Mixed ground surface (20/6862)
& 57.04$\pm$7.46
& 62.45$\pm$7.86
& 60.51$\pm$6.70
& 65.80$\pm$4.56
& 50.77$\pm$16.89
& 61.97$\pm$4.67
& 64.63$\pm$6.02
& 68.41$\pm$5.85
& \textbf{70.53$\pm$2.37} \\

4 & Dirt and sand (20/1806)
& 88.19$\pm$6.87
& 88.17$\pm$5.93
& 85.21$\pm$6.07
& 84.92$\pm$6.33
& 78.68$\pm$12.49
& 86.12$\pm$7.41
& 89.07$\pm$6.79
& \textbf{90.71$\pm$4.99}
& 88.34$\pm$4.48 \\

5 & Road (20/6667)
& 81.25$\pm$4.56
& 72.65$\pm$3.89
& \textbf{86.10$\pm$3.01}
& 81.34$\pm$5.98
& 70.92$\pm$6.25
& 79.96$\pm$4.22
& 74.16$\pm$4.70
& 82.12$\pm$4.69
& 82.91$\pm$2.90 \\

6 & Water (20/446)
& 99.51$\pm$0.60
& 99.33$\pm$1.58
& 98.97$\pm$1.12
& 99.17$\pm$1.20
& 98.65$\pm$2.10
& 99.08$\pm$0.79
& \textbf{99.98$\pm$0.07}
& 99.66$\pm$0.52
& 99.57$\pm$1.00 \\

7 & Building Shadow (20/2213)
& 81.54$\pm$7.28
& 81.79$\pm$10.01
& 88.52$\pm$3.23
& 86.34$\pm$5.58
& 85.23$\pm$2.73
& \textbf{89.31$\pm$2.45}
& 85.90$\pm$2.96
& 83.68$\pm$6.42
& 86.51$\pm$5.15 \\

8 & Building (20/6220)
& 94.73$\pm$0.95
& 90.28$\pm$5.28
& 93.77$\pm$2.51
& 93.61$\pm$1.68
& 91.74$\pm$3.22
& 93.59$\pm$2.33
& 94.14$\pm$1.77
& 93.13$\pm$3.03
& \textbf{95.98$\pm$1.19} \\

9 & Sidewalk (20/1365)
& 64.97$\pm$5.13
& 49.98$\pm$7.57
& 59.56$\pm$9.36
& 68.30$\pm$7.46
& 55.22$\pm$8.76
& 62.59$\pm$5.61
& 43.35$\pm$10.73
& 53.90$\pm$8.01
& \textbf{70.47$\pm$3.63} \\

10 & Yellow curb (20/163)
& 82.76$\pm$5.54
& 79.08$\pm$6.76
& 74.36$\pm$6.73
& 80.80$\pm$5.90
& 68.90$\pm$6.63
& 79.51$\pm$5.52
& 68.53$\pm$12.09
& 82.33$\pm$4.07
& \textbf{86.20$\pm$4.79} \\

11 & Cloth panels (20/249)
& 94.82$\pm$3.58
& 95.54$\pm$3.01
& 91.81$\pm$5.59
& 93.61$\pm$3.35
& 95.46$\pm$1.92
& 95.46$\pm$1.94
& 95.98$\pm$1.65
& 96.75$\pm$1.83
& \textbf{97.15$\pm$2.05} \\

\midrule

\multicolumn{2}{c}{OA (\%)}
& 82.53$\pm$1.95
& 79.54$\pm$1.76
& 82.66$\pm$1.13
& 83.41$\pm$1.04
& 77.15$\pm$2.76
& 83.07$\pm$1.03
& 81.85$\pm$1.07
& 83.29$\pm$1.53
& \textbf{85.20$\pm$1.02} \\

\multicolumn{2}{c}{AA (\%)}
& 82.66$\pm$0.65
& 79.87$\pm$1.20
& 82.18$\pm$1.60
& 83.29$\pm$1.24
& 77.03$\pm$1.42
& 82.90$\pm$0.94
& 79.59$\pm$1.51
& 83.15$\pm$0.74
& \textbf{85.86$\pm$0.71} \\

\multicolumn{2}{c}{Kappa (\%)}
& 77.52$\pm$2.35
& 73.87$\pm$2.14
& 77.77$\pm$1.36
& 78.65$\pm$1.27
& 70.97$\pm$3.19
& 78.22$\pm$1.22
& 76.63$\pm$1.32
& 78.51$\pm$1.84
& \textbf{80.94$\pm$1.20} \\

\bottomrule
\end{tabular}
}
\end{table*}

\begin{table*}[!t]
\centering
\caption{Classification performance comparison on the Trento dataset}
\label{tab:trento_sota}
\renewcommand{\arraystretch}{1.25}
\resizebox{\textwidth}{!}{
\begin{tabular}{c l ccccccccc}
\toprule
No. & Class (Train/Test)
& Coupled-CNNs
& FusionHCT
& HFSNet
& MICF-Net
& M2FNet
& DCU-Net
& ACFFN
& mPMCL
& Ours \\
\midrule

1 & Apple Trees (20/4014)
& 98.72$\pm$0.49
& 98.13$\pm$1.08
& 97.77$\pm$1.56
& 98.17$\pm$0.89
& 99.06$\pm$0.91
& 99.29$\pm$0.43
& 98.65$\pm$0.33
& 99.16$\pm$0.45
& \textbf{99.74$\pm$0.17} \\

2 & Buildings (20/2883)
& 96.98$\pm$1.00
& 92.96$\pm$5.00
& 97.53$\pm$1.49
& 97.06$\pm$1.76
& 96.40$\pm$2.09
& 97.12$\pm$1.54
& 97.40$\pm$1.39
& 96.26$\pm$2.22
& \textbf{98.33$\pm$0.41} \\

3 & Ground (20/459)
& 98.08$\pm$1.61
& 98.30$\pm$1.18
& 96.36$\pm$2.35
& 98.82$\pm$1.03
& 98.15$\pm$2.05
& \textbf{98.89$\pm$1.21}
& 98.24$\pm$1.09
& 98.43$\pm$1.14
& 98.37$\pm$1.04 \\

4 & Woods (20/9103)
& 99.90$\pm$0.12
& \textbf{100.00$\pm$0.00}
& 99.83$\pm$0.32
& 99.99$\pm$0.01
& 99.76$\pm$0.47
& \textbf{100.00$\pm$0.00}
& 99.81$\pm$0.49
& \textbf{100.00$\pm$0.01}
& \textbf{100.00$\pm$0.00 }\\

5 & Vineyard (20/10481)
& 99.98$\pm$0.04
& 96.98$\pm$3.26
& 98.09$\pm$1.90
& 99.70$\pm$0.42
& 99.85$\pm$0.18
& 99.74$\pm$0.35
& \textbf{100.00$\pm$0.00}
& 99.08$\pm$0.49
& 99.96$\pm$0.06 \\

6 & Roads (20/3154)
& 96.74$\pm$0.99
& 93.60$\pm$3.18
& 95.82$\pm$1.69
& \textbf{97.35$\pm$2.24}
& 94.39$\pm$3.76
& 97.33$\pm$2.03
& 96.62$\pm$1.91
& 93.74$\pm$2.38
& 97.22$\pm$0.86 \\

\midrule

\multicolumn{2}{c}{OA (\%)}
& 99.13$\pm$0.13
& 97.33$\pm$1.30
& 98.25$\pm$0.77
& 99.07$\pm$0.21
& 98.79$\pm$0.37
& 99.24$\pm$0.21
& 99.13$\pm$0.18
& 98.53$\pm$0.43
& \textbf{99.48$\pm$0.11}\\

\multicolumn{2}{c}{AA (\%)}
& 98.40$\pm$0.28
& 96.66$\pm$0.97
& 97.56$\pm$0.61
& 98.51$\pm$0.39
& 97.93$\pm$0.78
& 98.73$\pm$0.33
& 98.45$\pm$0.29
& 97.78$\pm$0.69
& \textbf{98.94$\pm$0.24} \\

\multicolumn{2}{c}{Kappa (\%)}
& 98.84$\pm$0.17
& 96.45$\pm$1.71
& 97.67$\pm$1.02
& 98.76$\pm$0.27
& 98.38$\pm$0.49
& 98.99$\pm$0.28
& 98.84$\pm$0.24
& 98.04$\pm$0.57
& \textbf{99.30$\pm$0.15} \\

\bottomrule
\end{tabular}
}
\end{table*}

\begin{table}[!t]
\centering
\caption{Feature compactness evaluation}
\label{tab:dbi_silhouette}
\renewcommand{\arraystretch}{1.5}
\setlength{\tabcolsep}{6pt}
\begin{tabular}{lccc}
\toprule
\textbf{Datasets}
& \textbf{Houston}
& \textbf{MUUFL}
& \textbf{Trento} \\
& DBI $\downarrow$ / Sil. $\uparrow$
& DBI $\downarrow$ / Sil. $\uparrow$
& DBI $\downarrow$ / Sil. $\uparrow$ \\
\midrule
Baseline
& 1.01 / 0.43
& 1.44 / 0.25
& 0.65 / 0.65 \\

Baseline + CPGA
& \textbf{0.67} / \textbf{0.63} 
& \textbf{1.03} / \textbf{0.38}
& \textbf{0.51} / \textbf{0.73} \\
\bottomrule
\end{tabular}

\vspace{4pt}
\parbox{\linewidth}{\raggedright Lower DBI ($\downarrow$) and higher Silhouette Score ($\uparrow$) indicate tighter intra-class clusters and clearer inter-class separation.}
\end{table}

\begin{table}[!t]
\centering
\caption{Effect of knowledge distillation on overall accuracy (OA\%)}
\label{tab:distillation}
\renewcommand{\arraystretch}{1.2}
\setlength{\tabcolsep}{10pt}
\begin{tabular}{lccc}
\toprule
\textbf{Method} & \textbf{Houston} & \textbf{MUUFL} & \textbf{Trento} \\
\midrule
CPTFNet (w/o distillation) & 94.57 & 83.85 & 99.42 \\
CPTFNet (with distillation) & \textbf{95.06} & \textbf{85.20} & \textbf{99.48} \\
\bottomrule
\end{tabular}
\end{table}

\begin{table*}[!t]
\centering
\caption{Ablation study on Houston, MUUFL, and Trento datasets}
\label{tab:ablation_data}
\renewcommand{\arraystretch}{1.5}
\setlength{\tabcolsep}{12pt}  
\begin{tabular}{cc|ccc|ccc|ccc}
\toprule
\multicolumn{2}{c|}{\textbf{Module}}
& \multicolumn{3}{c|}{\textbf{Houston}}
& \multicolumn{3}{c|}{\textbf{MUUFL}}
& \multicolumn{3}{c}{\textbf{Trento}} \\
\cmidrule(lr){1-2}
\cmidrule(lr){3-5}
\cmidrule(lr){6-8}
\cmidrule(lr){9-11}
\textbf{CPGA} & \textbf{TFC}
& \textbf{OA} & \textbf{AA} & \textbf{Kappa}
& \textbf{OA} & \textbf{AA} & \textbf{Kappa}
& \textbf{OA} & \textbf{AA} & \textbf{Kappa} \\
\midrule
$\times$ & $\times$
& 94.66 & 95.48 & 94.22
& 83.89 & 85.45 & 79.32
& 99.36 & 98.73 & 99.14 \\
$\checkmark$ & $\times$
& 94.99 & 95.74 & 94.58
& 85.02 & 85.79 & 80.71
& 99.38 & 98.84 & 99.18 \\
$\checkmark$ & $\checkmark$
& \textbf{95.06} & \textbf{95.81} & \textbf{94.66}
& \textbf{85.20} & \textbf{85.86} & \textbf{80.94}
& \textbf{99.48} & \textbf{98.94} & \textbf{99.30} \\
\bottomrule
\end{tabular}
\end{table*}

\subsection{Dataset Description}
The Houston2013 dataset \cite{debes2014hyperspectral} was collected over the University of Houston and surrounding urban areas. It contains 144 HSI bands and a single-band LiDAR, with an image size of $349 \times 1905$ pixels at 2.5 m resolution. A total of 15,029 labeled samples across 15 classes are provided.

The MUUFL dataset \cite{gader2013muufl} was collected over the University of Southern Mississippi (Gulfport campus). It offers 64 HSI bands and dual-band LiDAR at $325 \times 220$ pixels. The dataset includes 53,687 labeled samples from 11 classes.

The Trento dataset \cite{rasti2017hyperspectral} was acquired over a rural area in southern Trento, Italy. The HSI has 63 bands and the LiDAR is single-band, with a spatial size of $166 \times 600$ pixels at 1 m resolution. It contains 30,214 labeled samples distributed across 6 classes.

For all datasets, we follow the same protocol: 20 samples per class for training, the rest for testing. 

\subsection{Experimental Setup}
All experiments use PyTorch 2.0.0 with CUDA 11.8, Python 3.8.20, and an NVIDIA RTX 4070 GPU. 

We use the Adam optimizer with an initial learning rate of 0.001. The patch size is $9 \times 9$, and the batch size is 64. We train for 300 epochs. We report overall accuracy (OA), average accuracy (AA), Kappa coefficient ($\kappa \times 100$), and per-class accuracy. All results are averaged over 10 random seeds, with mean and standard deviation reported.

\subsection{Performance Comparison and Analysis}
To verify the effectiveness of the proposed CPTFNet model, we compared it with several advanced HSI and LiDAR joint classification models, including Coupled-CNNs \cite{hang2020classification}, FusionHCT \cite{zhao2023joint}, HFSNet \cite{song2024joint}, MICF-Net \cite{tang2024multiple}, M2FNet \cite{sun2024multiscale}, DCU-Net \cite{jiao2025dynamic}, ACFFN \cite{zhong2026adaptive}, and mPMCL \cite{liu2026positive}. 
All experiments were carried out in the same environment, and each compared method was configured according to its original paper.
Tables~\ref{tab:houston_sota}--\ref{tab:trento_sota} list the OA, AA, Kappa, and per-class accuracy.

\begin{figure*}[!t]
  \centering
  \captionsetup{justification=raggedright}
  \setlength{\tabcolsep}{1.0pt} 
  \subfloat[center][]{\rotatebox{90}{\includegraphics[width=0.48\textwidth]{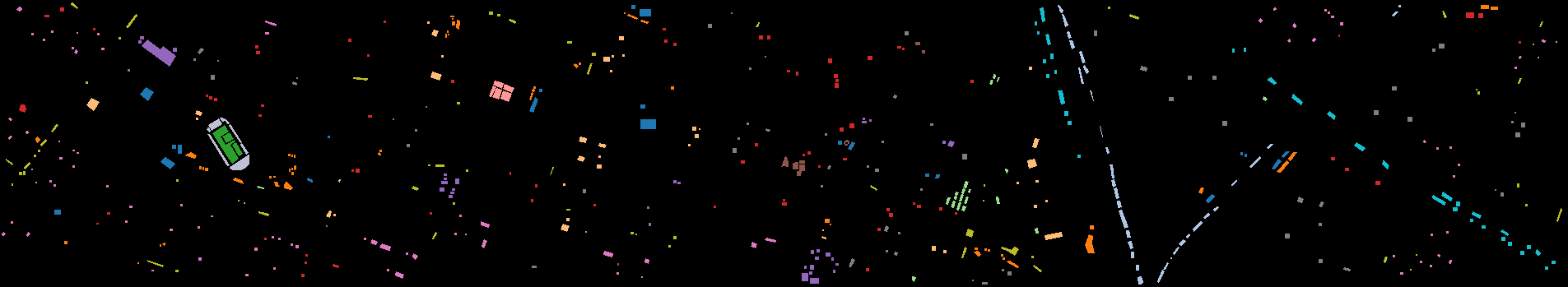}}\label{fig:gt_houston_map}}
  \;
  \subfloat[]{\rotatebox{90}{\includegraphics[width=0.48\textwidth]{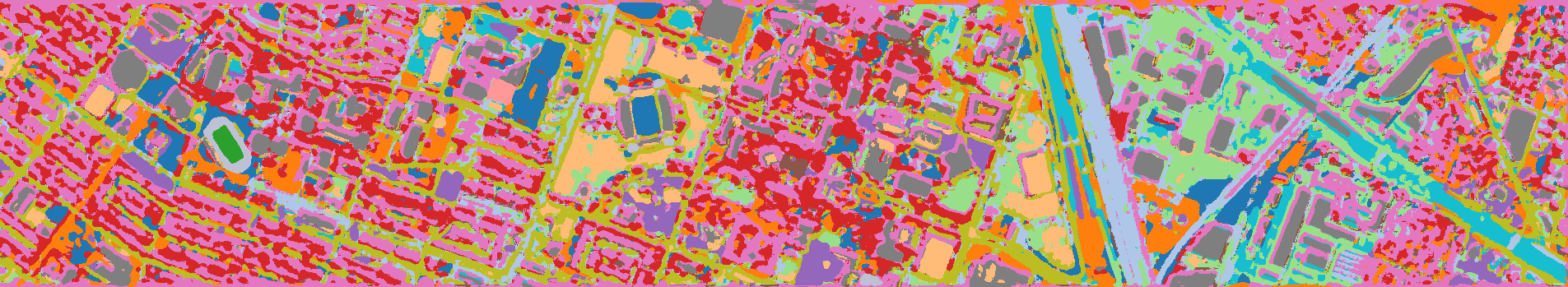}}\label{fig:Coupled-CNNs_houston_map}}
  \;
  \subfloat[]{\rotatebox{90}{\includegraphics[width=0.48\textwidth]{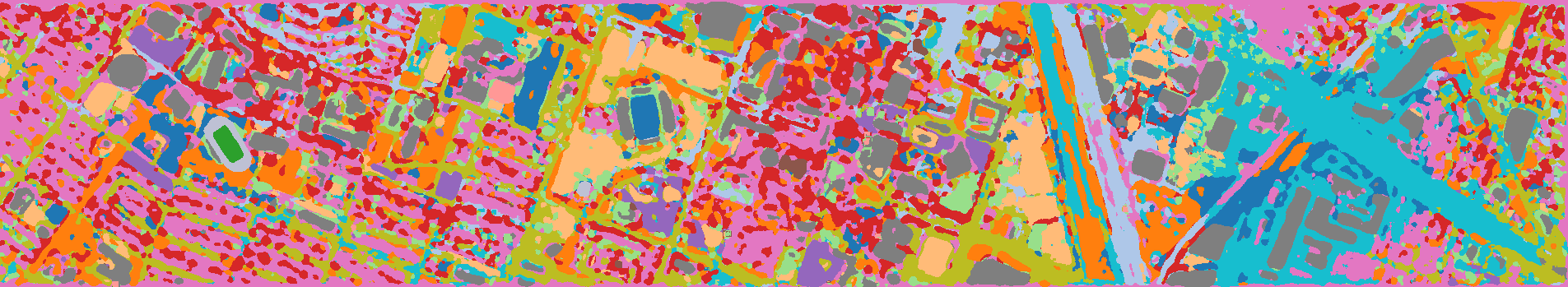}}\label{fig:Fusion_HCT_houston_map}}
  \;
  \subfloat[]{\rotatebox{90}{\includegraphics[width=0.48\textwidth]{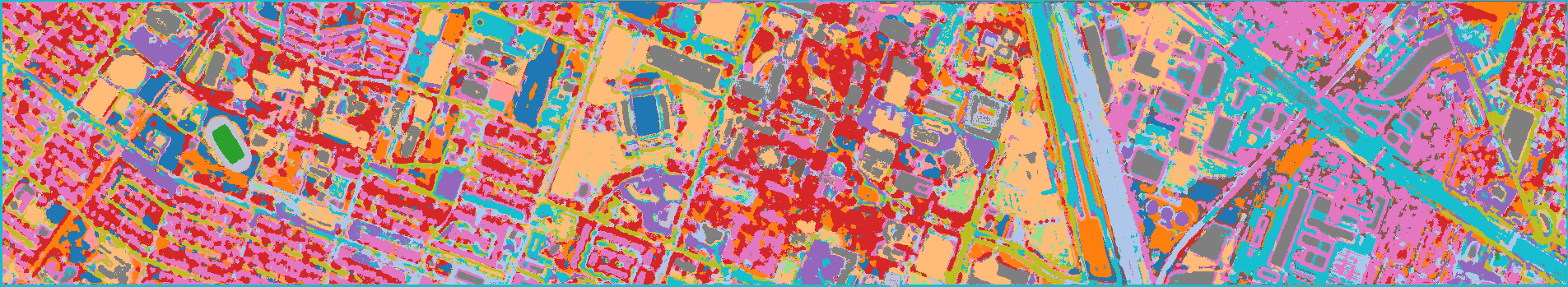}}\label{fig:HFSNet_houston_map}}
  \;
  \subfloat[]{\rotatebox{90}{\includegraphics[width=0.48\textwidth]{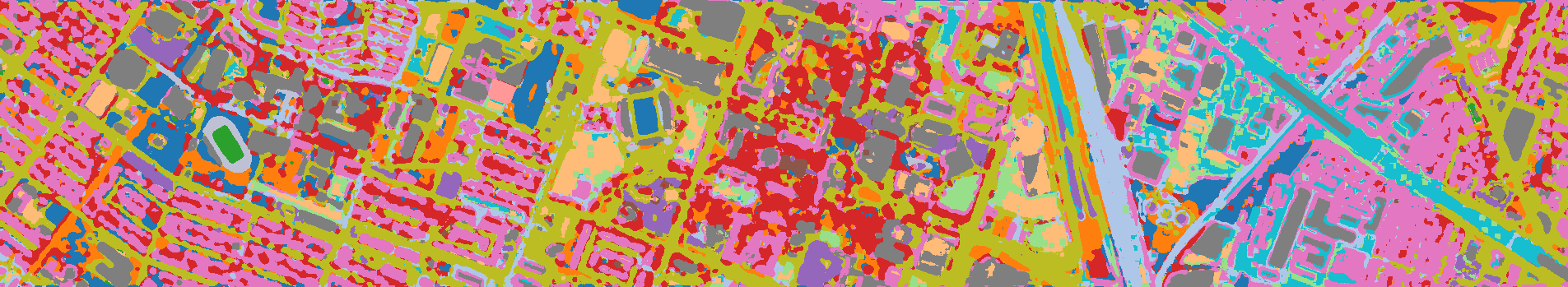}}\label{fig:MICF-Net_houston_map}}
  \;
  \subfloat[]{\rotatebox{90}{\includegraphics[width=0.48\textwidth]{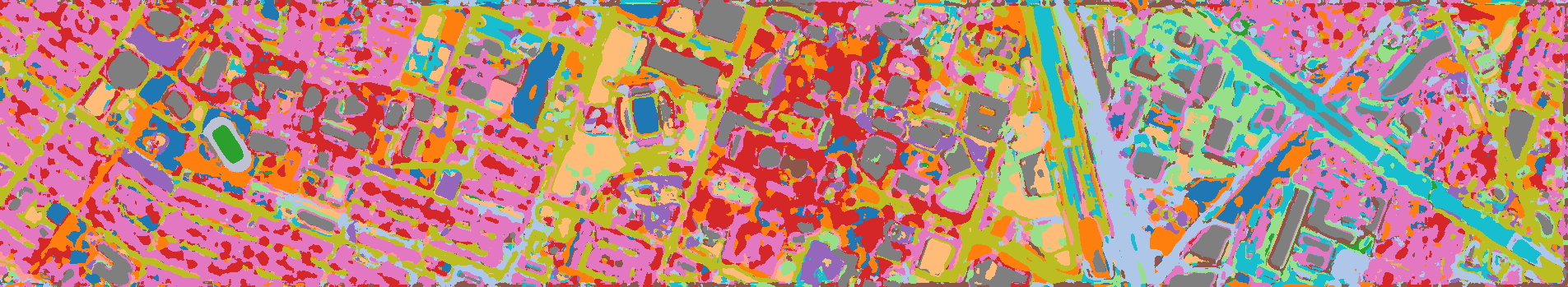}}\label{fig:M2FNet_houston_map}}
  \;
  \subfloat[]{\rotatebox{90}{\includegraphics[width=0.48\textwidth]{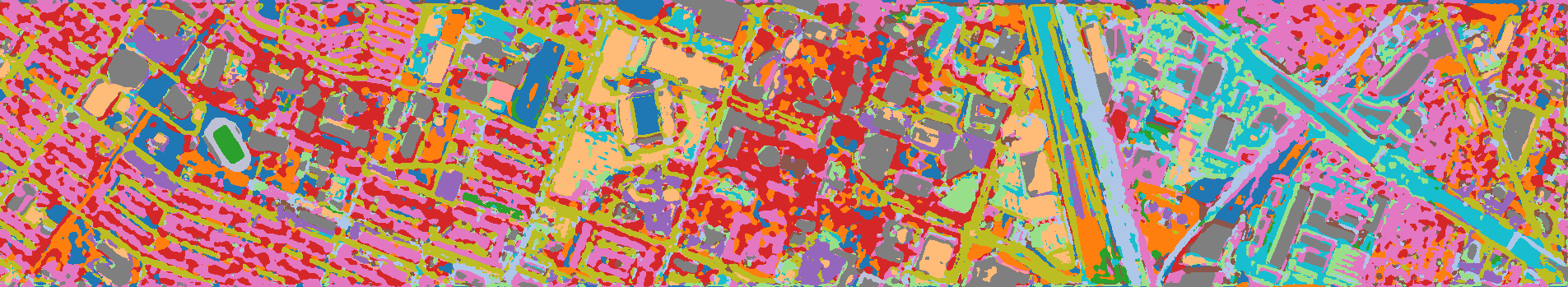}}\label{fig:DCU-net_houston_map}}
  \;
  \subfloat[]{\rotatebox{90}{\includegraphics[width=0.48\textwidth]{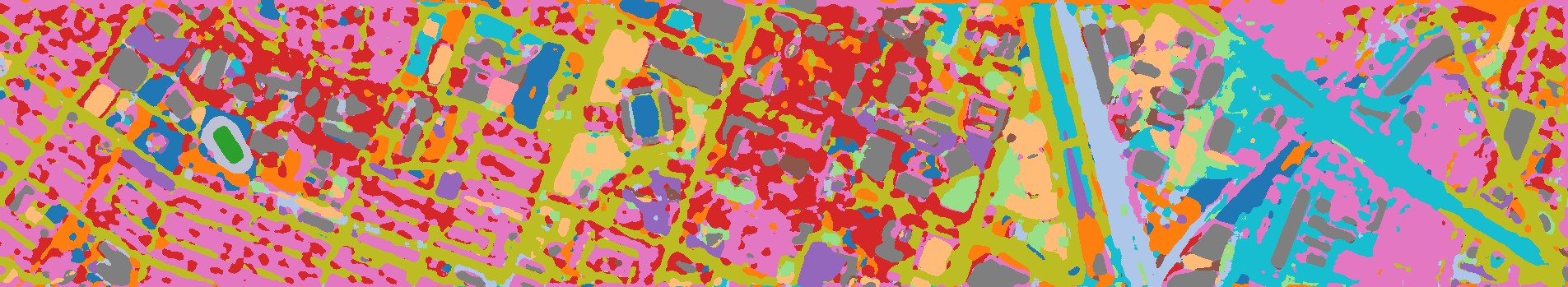}}\label{fig:ACFFN_houston_map}}
  \;
  \subfloat[]{\rotatebox{90}{\includegraphics[width=0.48\textwidth]{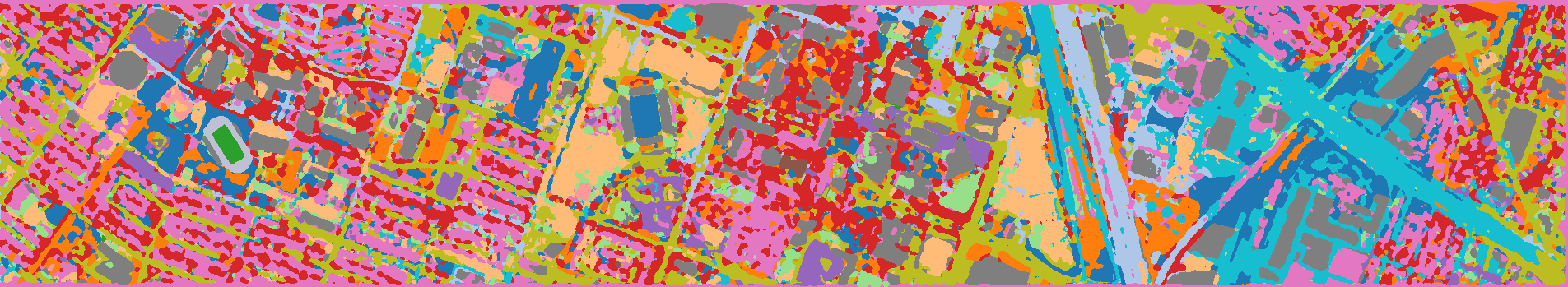}}\label{fig:mPMCL_houston_map}}
  \;
  \subfloat[]{\rotatebox{90}{\includegraphics[width=0.48\textwidth]{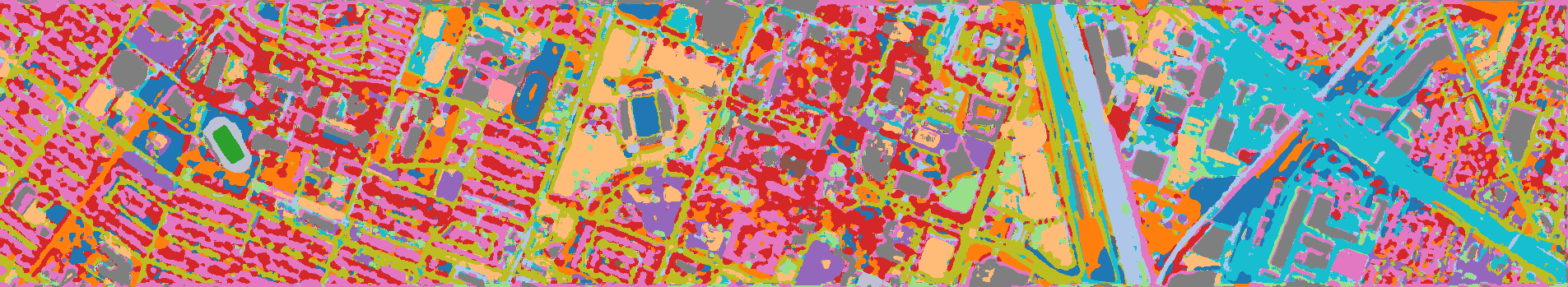}}\label{fig:Ours_houston_map}}

  \includegraphics[width=1\textwidth]{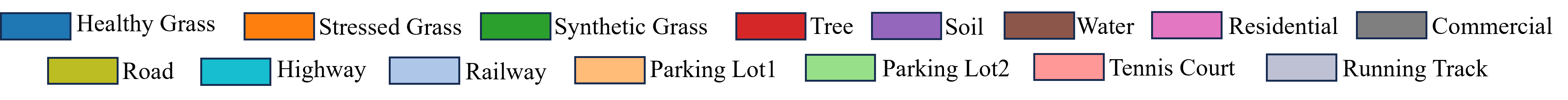}

  \caption{Classification maps for the Houston2013 dataset. (a) Ground truth map. (b) Coupled-CNNs. (c) FusionHCT. (d) HFSNet. (e) MICF-Net. (f) M2FNet. (g) DCU-Net. (h) ACFFN. (i) mPMCL. (j) Proposed.}
  \label{fig:houston_cls_maps}
\end{figure*}

\begin{figure*}[!t]
  \centering
  \captionsetup{justification=raggedright}
  \setlength{\tabcolsep}{3pt} 
  \subfloat[]{\includegraphics[width=0.18\textwidth]{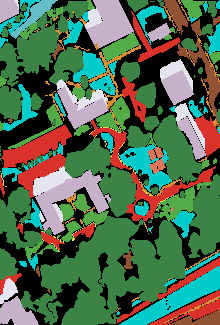}\label{fig:gt_MUUFL_map}}
  \hspace{3pt} 
  \subfloat[]{\includegraphics[width=0.18\textwidth]{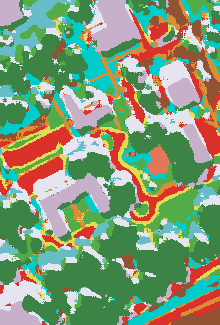}\label{fig:Coupled-CNNs_MUUFL_map}}
  \hspace{3pt}
  \subfloat[]{\includegraphics[width=0.18\textwidth]{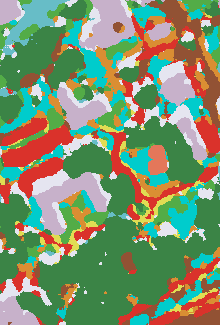}\label{fig:Fusion_HCT_MUUFL_map}}
  \hspace{3pt}
  \subfloat[]{\includegraphics[width=0.18\textwidth]{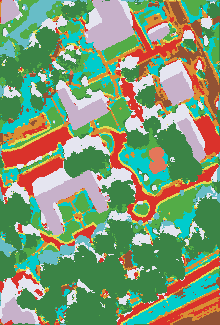}\label{fig:HFSNet_MUUFL_map}}
  \hspace{3pt}
  \subfloat[]{\includegraphics[width=0.18\textwidth]{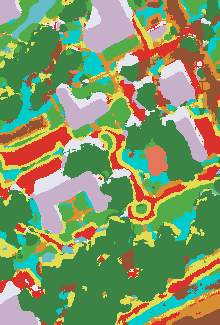}\label{fig:MICF-Net_MUUFL_map}}
  
  \vspace{3pt} 
  
  \subfloat[]{\includegraphics[width=0.18\textwidth]{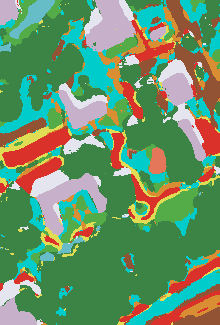}\label{fig:M2FNet_MUUFL_map}}
  \hspace{3pt}
  \subfloat[]{\includegraphics[width=0.18\textwidth]{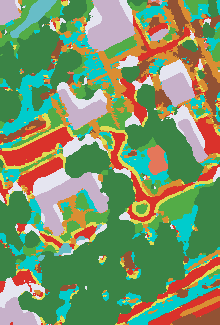}\label{fig:DCU-net_MUUFL_map}}
  \hspace{3pt}
  \subfloat[]{\includegraphics[width=0.18\textwidth]{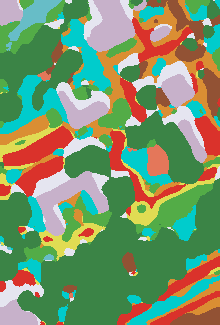}\label{fig:ACFFN_MUUFL_map}}
  \hspace{3pt}
  \subfloat[]{\includegraphics[width=0.18\textwidth]{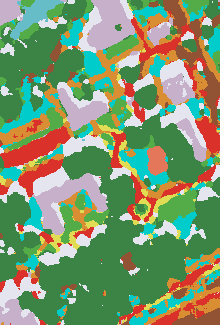}\label{fig:mPMCL_MUUFL_map}}
  \hspace{3pt}
  \subfloat[]{\includegraphics[width=0.18\textwidth]{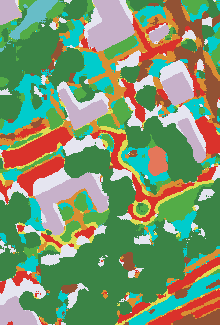}\label{fig:Ours_MUUFL_map}}

  \includegraphics[width=0.9\textwidth]{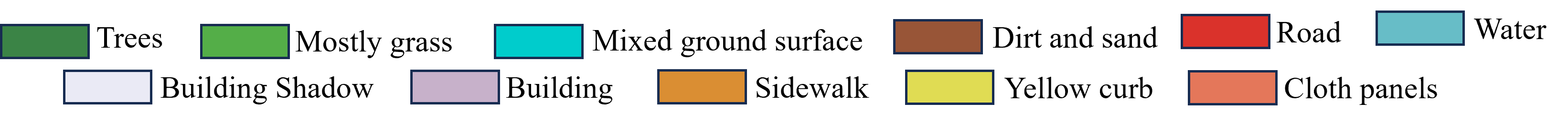}
  
  \caption{Classification maps for the MUUFL dataset. (a) Ground truth map. (b) Coupled-CNNs. (c) FusionHCT. (d) HFSNet. (e) MICF-Net. (f) M2FNet. (g) DCU-Net. (h) ACFFN. (i) mPMCL. (j) Proposed.}
  \label{fig:MUUFL_cls_maps}
\end{figure*}

{(1) Overall Performance:}
CPTFNet achieves the best results on all three datasets. On Houston2013, it outperforms both Coupled-CNNs and mPMCL, which are tied for second-best, by 0.72\% in OA. On MUUFL, which contains heavy shadow and mixed pixels, it achieves a 1.79\% OA gain over MICF-Net. On the simpler Trento scene, it still improves by 0.24\% over DCU-Net in OA. The improvements on all three datasets show that CPTFNet performs well on both complex urban and simpler rural scenes.

{(2) Prototype Guidance for Intra-Class Compactness:}
\label{sec:cpga_analysis}
existing fusion methods provide limited category-associated semantic guidance during cross-modal interaction, which may constrain the discriminability of fused features. CPGA constructs modality-aware category-associated semantic prototypes and uses them as semantic anchors for cross-modal feature enhancement. This promotes more compact intra-class distributions and better inter-class separability.

The effect of CPGA is most visible on categories that are easily confused. 
On MUUFL, Sidewalk and Yellow curb share highly similar spectra with Road.
On these two classes, all compared methods struggle, with Sidewalk accuracy ranging from 43.35\% (ACFFN) to 68.30\% (MICF-Net).
CPTFNet reaches 70.47\% on Sidewalk (+2.17\% over the best competitor MICF-Net) and 86.20\% on Yellow curb (+3.44\% over Coupled-CNNs).
On Houston, Healthy Grass and Stressed Grass form a similarly confusing pair; CPTFNet achieves 94.91\% and 98.18\%, outperforming all compared methods.
On these confusable categories, prototype guidance yields consistent improvements, whereas conventional feature-level interactions alone may be insufficient to distinguish these confusable categories.

To verify this quantitatively, we measure the Davies-Bouldin Index (DBI) and Silhouette Score (Sil.) before and after adding CPGA. Table~\ref{tab:dbi_silhouette} compares the two cases, where Baseline denotes the model without CPGA and TFC, trained with the same distillation-based
regularizer as the complete model.
On MUUFL, where modality heterogeneity is strongest, DBI drops from 1.44 to 1.03 and the Silhouette Score rises from 0.25 to 0.38.
On Houston and Trento, DBI decreases from 1.01 to 0.67 and from 0.65 to 0.51, respectively.
CPGA therefore yields tighter intra-class clusters and clearer inter-class separation on all three datasets.

{(3) Task Feedback for Hard Sample Correction:}
\label{sec:tfc_analysis}
conventional one-stage fusion methods typically lack an explicit mechanism for feeding prediction errors back into feature refinement. Consequently, misclassified training samples, particularly those near class boundaries or from confusable categories, may remain inadequately corrected. TFC introduces task-level prediction feedback to refine their fused features during training.

TFC appears particularly helpful for categories with high intra-class variability. On MUUFL, Building spans rooftops of different materials and shapes; CPTFNet achieves 95.98\%, outperforming ACFFN by 1.84\% and Coupled-CNNs by 1.25\%. On Houston, Tree exhibits diverse canopy shapes and spectral responses across species; CPTFNet attains 99.31\%, surpassing MICF-Net (98.58\%). These improvements suggest that task feedback is beneficial for categories with substantial intra-class variation, where diverse spectral and structural patterns make feature representation more challenging.

{(4) Further Analysis:}
CPTFNet exhibits lower variance than most competitors. On MUUFL, our OA standard deviation is $\pm$1.02\%, substantially lower than Coupled-CNNs ($\pm$1.95\%) and M2FNet ($\pm$2.76\%), while achieving much higher absolute OA. On Trento, CPTFNet achieves the lowest standard deviation on all three metrics among the compared methods. To examine the effect of EMA-based distillation, we compare the full CPTFNet with and without distillation while keeping the network configuration unchanged. As shown in Table~\ref{tab:distillation}, incorporating distillation leads to consistent improvements in OA on all three datasets, with gains of 0.49\%, 1.35\%, and 0.06\% on Houston, MUUFL, and Trento, respectively. The gain is largest on MUUFL, where the two modalities are the most heterogeneous.

\subsection{Ablation Studies}
Table~\ref{tab:ablation_data} reports the module ablation results. Adding CPGA to the baseline improves OA from 83.89\% to 85.02\% on MUUFL, 94.66\% to 94.99\% on Houston, and 99.36\% to 99.38\% on Trento. Building TFC on top of CPGA further raises OA to 85.20\%, 95.06\%, and 99.48\%, respectively. Since TFC affects feature learning during training, its benefit is reflected in the inference performance even though the correction branch is disabled at test time. This result also shows that the proposed refinement mechanism remains effective after category-prototype guidance is introduced. The larger gain from CPGA on MUUFL may be attributed to the greater spectral-structural ambiguity in this dataset.

\subsection{Qualitative Visualization}
For visual comparison, Figs.~\ref{fig:houston_cls_maps} show the classification maps of different methods on the three datasets, which are consistent with the quantitative results in Tables~\ref{tab:houston_sota}--\ref{tab:trento_sota}. CPTFNet produces spatially coherent predictions with fewer scattered errors and clearer class boundaries. This advantage is most evident on the confusable categories of Houston, such as Healthy Grass and Stressed Grass. It is also clear in the shadowed and mixed-pixel regions of MUUFL, where competing methods tend to produce fragmented predictions.

\section{Conclusion}
This work proposes CPTFNet, a progressive framework for HSI-LiDAR classification that integrates category-associated semantic guidance with task-driven feature refinement. Specifically, CPGA employs prototype-guided cross-modal attention to enhance HSI features, while TFC uses training-time task feedback to refine misclassified fused features. Experiments on three public HSI-LiDAR datasets demonstrate the effectiveness of CPTFNet, which achieves OA values of 95.06\%, 85.20\%, and 99.48\% on Houston2013, MUUFL, and Trento, respectively, outperforming the strongest competitors by 0.72\%, 1.79\%, and 0.24\%.

Despite its effectiveness, the current TFC mechanism identifies misclassified samples based on preliminary predictions and refines their features only after classification errors have been detected. Future work may explore uncertainty-aware error prediction to identify potentially unreliable samples earlier and enable more proactive feature refinement. In addition, the proposed prototype-guided and feedback-driven framework may be extended to other multimodal fusion tasks.

\bibliographystyle{ieeetr}
\bibliography{reference}

\end{document}